%% file: main.tex
\chardef\paperltxflag=0
\ifdefined\shipout
\else
  \chardef\paperltxflag=1
\fi

\PassOptionsToPackage{table,dvipsnames}{xcolor}
\documentclass[10pt,letterpaper]{paper}

\ifnum\paperltxflag=0
  \usepackage[english]{babel}
  \usepackage[skins]{tcolorbox}
\fi

\input{layout/preamble}
\input{layout/title_setup}
\input{frontmatter/metadata}

\begin{document}
\suppressfloats[t]
\papermaketitle
\vspace{-3mm}
\input{figures/budget_horizon}
\input{sections/introduction}
\input{sections/related_work}
\input{sections/method}
\input{sections/experiments}
\input{sections/conclusion}
\FloatBarrier
\bibliographystyle{plainnat}
{\small\setlength{\bibsep}{3pt}\bibliography{main}}
\input{appendices/appendix}

\end{document}

%% file: layout/preamble.tex
\pdfmapfile{=fonts/inter/Inter.map}
\usepackage{lmodern}

\usepackage{amssymb,amsfonts}
\usepackage{float,tabularx,array,colortbl,wrapfig}

\newcommand{\corrmark}{*}
\newcommand{\eqmark}{\dagger}

\setcitestyle{authoryear,round,semicolon}
\renewcommand{\titlelogoraise}{-2mm}
\AtBeginDocument{\fancyhead{}
  \fancyhead[C]{\headerlogo{\raisebox{\titlelogoraise}{\input{layout/institution_logos}}}}}
\AtBeginDocument{\urlstyle{sf}}
\usepackage{environ}
\newcommand{\continuationLoss}{\mathcal{L}}

\newsavebox{\tablewidthbox}
\newcommand{\tablemaxwidth}[2]{%
  \sbox{\tablewidthbox}{#2}%
  \ifdim\wd\tablewidthbox>#1\relax
    \resizebox{#1}{!}{\usebox{\tablewidthbox}}%
  \else
    \usebox{\tablewidthbox}%
  \fi
}

\newcommand{\appendixTableStyle}{%
  \normalfont\small
  \setlength{\tabcolsep}{5pt}%
  \renewcommand{\arraystretch}{1.08}%
}

%% file: layout/institution_logos.tex
\providecommand{\institutionlogoshift}{0mm}%
\begingroup%
  \newcommand{\alignedinstitutionlogo}[1]{%
    \raisebox{\dimexpr2.7mm-.5\height+\institutionlogoshift\relax}[13mm][0pt]{#1}}%
  \newcommand{\institutionlogodivider}{%
    \alignedinstitutionlogo{\textcolor{black!22}{\rule{0.5pt}{8mm}}}}%
  \makebox[\textwidth][l]{%
    \alignedinstitutionlogo{%
      \includegraphics[height=11mm,trim=91.5bp 45.75bp 198.75bp 57bp,clip]{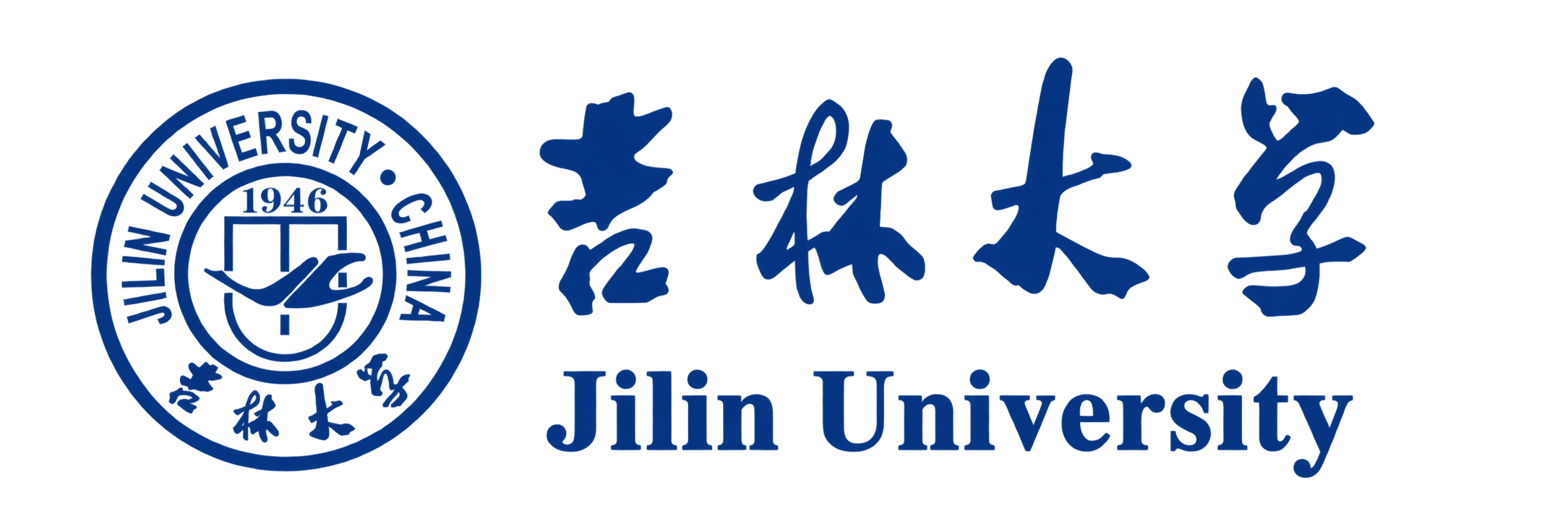}}%
    \hspace{2.5mm}%
    \institutionlogodivider
    \hspace{3.5mm}%
    \alignedinstitutionlogo{%
      \includegraphics[height=10mm]{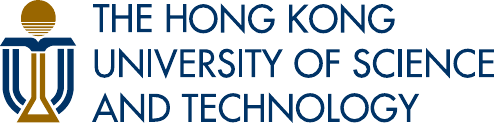}}%
    \hfill
    \alignedinstitutionlogo{%
      \includegraphics[height=6mm]{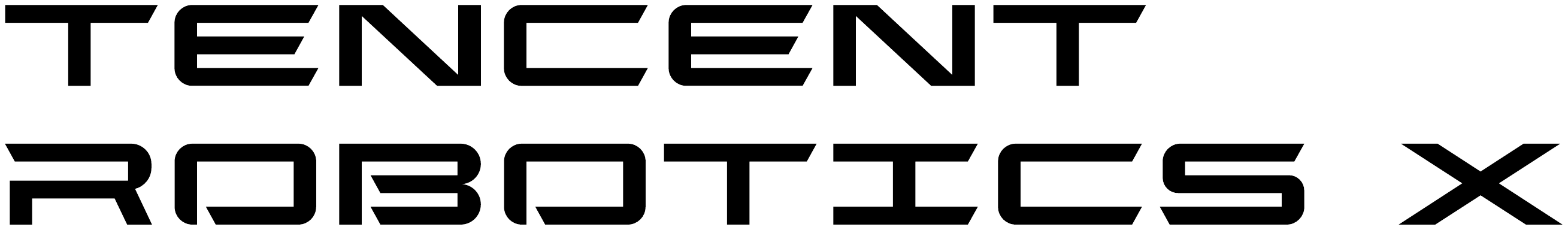}}%
  }%
\endgroup%

%% file: layout/title_setup.tex
\ifnum\paperltxflag=0
  \let\paperauthor\author
  \let\papermaketitle\maketitle
  \let\paperabstract\abstract
  \let\abstract\relax
  
  \NewEnviron{abstract}{\global\let\abstractbody\BODY}
  \input{frontmatter/abstract}
\fi
\ifnum\paperltxflag=1
  \usepackage{latexml}
  \makeatletter
  \newcommand\paperauthor[2][]{\author{#2\textsuperscript{#1}}}
  \newcommand\paper@affils{}
  \newcommand\paper@contribs{}
  \newcommand\paper@meta{}
  \newcommand\paper@addnote[3]{%
    \ifx#1\@empty\else\appto#1{;\ }\fi
    \appto#1{\textsuperscript{#2}#3}}
  \providecommand\affiliation{}
  \renewcommand\affiliation[2][]{%
    \paper@addnote\paper@affils{#1}{#2}}
  \providecommand\contribution{}
  \renewcommand\contribution[2][]{%
    \paper@addnote\paper@contribs{#1}{#2}}
  \providecommand\metadata{}
  \renewcommand\metadata[2][]{%
    \appto\paper@meta{#1:\,#2\par}}
  \providecommand\paperabstract[1]{}
  \providecommand\sftextbf[1]{{\sffamily\bfseries #1}}
  \definecolor{accentcolor}{HTML}{3A3A3C}
  \newcommand\papermaketitle{%
    \begin{titlepage}
      \maketitle
      \begin{center}
        \small\paper@affils\par
        \paper@contribs\par
      \end{center}
      \lxWithAnnotation{:name=Abstract}{\input{frontmatter/abstract}}
    \end{titlepage}
    \begin{center}
      \small\paper@meta
    \end{center}%
  }
  \makeatother
\fi

%% file: frontmatter/abstract.tex
\begin{abstract}
  Continued adaptation of task-adapted vision-language-action (VLA) policies aims to improve performance under limited training budgets.
  Temporal resampling reallocates training effort across trajectory moments, but uncorrected non-uniform sampling also shifts the baseline continuation objective, with uncertain effects on adaptation.
  We introduce Residual-Guided Temporal Resampling (ReTime), which uses Flow-Matching residuals from a frozen starting policy to prioritize high-error moments while applying importance correction to preserve the baseline continuation objective and its expected raw gradient.
  Across six simulation and real-world settings with Florence and Qwen backbones, ReTime achieves the highest average performance among the evaluated methods.
  On SimplerEnv with the Florence backbone, 500 additional updates improve success by 24.91 percentage points over the starting policy and 12.76 points over the strongest continuation baseline.
  In a separate ablation, adding importance correction under the same temporal proposal increases strict success by 4.69 percentage points.
  During extended training on the phone packing task with Florence, ReTime continues to improve after Uniform begins to decline.
  At epoch 60, ReTime reaches 86.7\% task progress, 30.0 percentage points above Uniform.
  These findings highlight the complementary benefits of targeted temporal allocation and importance correction for efficient continued VLA adaptation.
\end{abstract}

%% file: frontmatter/metadata.tex
\newcommand{\papertitle}{Same Objective, Different Moments: Residual-Guided Temporal Resampling for VLA Continuation}
\newcommand{\paperauthors}{Yu Liu and Chengyu Miao and Tianlv Huang and Hanyang Yu and Wei Han and Hetian Guo and Haitao Lin and Xuan Song and Jingbo Zhang and Zipei Fan}
\title{\papertitle}
\paperauthor[1,2,\eqmark]{Yu~Liu}
\paperauthor[1,\eqmark]{Chengyu~Miao}
\paperauthor[1]{Tianlv~Huang}
\paperauthor[3]{Hanyang~Yu}
\paperauthor[1]{Wei~Han}
\paperauthor[1]{Hetian~Guo}
\paperauthor[2]{Haitao~Lin}
\paperauthor[1]{Xuan~Song}
\paperauthor[2,\corrmark]{Jingbo~Zhang}
\paperauthor[1,\corrmark]{Zipei~Fan}
\affiliation[1]{Jilin University}
\affiliation[2]{Tencent Robotics X}
\affiliation[3]{The Hong Kong University of Science and Technology}
\contribution[\eqmark]{Equal contribution}
\contribution[\corrmark]{Corresponding authors}
\paperabstract{\small\abstractbody}
\metadata[Project page]{\url{https://rainyrobo.github.io/ReTime/}%
  \ifnum\paperltxflag=1\par\else\hfill\fi
  \textbf{Date:} \today}
\hypersetup{pdftitle={\papertitle},pdfauthor={\paperauthors}}

%% file: figures/budget_horizon.tex
\begingroup
  \setlength{\intextsep}{0pt}
  \begin{figure}[H]
    \centering
    \ifnum\paperltxflag=1
      \lxAddAnnotation{:cssstyle={width:100\%;box-sizing:border-box;margin-inline:auto}}
      \lxWithAnnotation{:cssstyle={width:100\%;max-width:100\%;height:auto}}{%
        \includegraphics[width=\linewidth]{figures/assets/budget_horizon}}
    \else
      \includegraphics[width=0.83\linewidth]{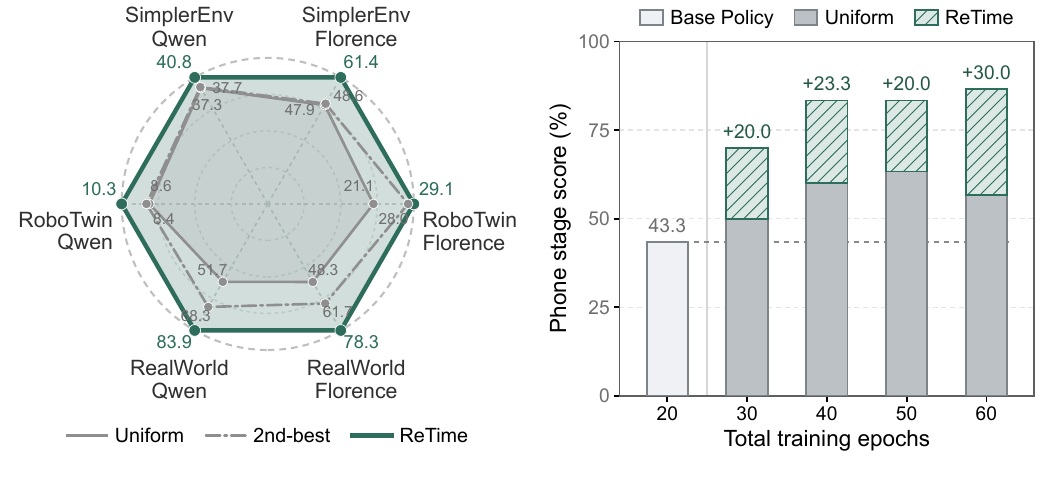}
    \fi
    \caption{\textbf{Finite-budget continued adaptation.} ReTime achieves the highest average performance in each of six simulation and real-world settings (left). On the phone packing task with Florence, task progress continues to increase with ReTime after it begins to decline with Uniform (right).}
    \label{fig:budget_horizon}
  \end{figure}
\endgroup

%% file: sections/introduction.tex
\section{Introduction}
\label{sec:introduction}

Recent robot foundation models leverage large-scale vision-language pretraining and diverse robot demonstrations to learn transferable representations and generalizable control policies~\citep{brohan2023rt2,kim2025openvla,black2025pi05,physicalintelligence2026pi07,yu2026steer}.
Task-specific post-training further adapts these generalist policies to downstream tasks or robot embodiments using domain-specific demonstrations~\citep{black2024pi0,kim2025oft,liu2026plawvla,liu2026beliefvla,liu2026segowam}.
For example, A4A pretrains policies to predict the motion of interaction-relevant 3D points in human demonstrations, then fine-tunes them on robot actions~\citep{han2026a4a}.
However, a single adaptation stage may not fully exploit the potential of the resulting policy, and further training on the same task data can still yield additional gains~\citep{liu2026longlived,jiang2026vlagse,hancock2026actions,physicalintelligence2025pi06}.
This motivates \emph{continued adaptation}: further training an already task-adapted policy under a fixed update budget.

Different moments within a demonstration may contribute unequally to optimization.
A natural approach is to reallocate a fixed training budget across trajectory moments via temporal resampling.
Existing methods do so through keyframe weighting~\citep{wen2021keyframe}, demonstration compression~\citep{guo2025demospeedup}, transition filtering~\citep{zhang2026scizor}, frame selection or remapping~\citep{yu2026frameskip}, and loss-based importance sampling~\citep{katharopoulos2018importance}.
However, in continued adaptation, uncorrected non-uniform temporal sampling not only increases exposure to selected moments but also assigns them greater weight in the optimization objective, thereby shifting the objective away from the baseline continuation objective.
This coupling makes it difficult to distinguish the effects of temporal allocation from those of objective reweighting.
This motivates a central question: Can we allocate a limited training budget more effectively across trajectory moments while preserving the baseline continuation objective?

We introduce \emph{Residual-Guided Temporal Resampling} (ReTime), which decouples temporal sampling frequency from its contribution to the baseline continuation objective.
ReTime uses Flow-Matching residuals from a frozen starting policy to construct a non-uniform temporal proposal, prioritizing moments where the policy exhibits larger prediction errors.
Importance correction compensates for the resulting sampling shift, preserving the baseline continuation objective and its expected raw gradient.
This decoupling establishes temporal allocation as an independent optimization dimension, enabling targeted use of limited training budgets while maintaining the baseline continuation objective.

Across six simulation and real-world settings with Florence and Qwen, ReTime achieves the highest average performance among the evaluated methods (Figure~\ref{fig:budget_horizon}, left).
On SimplerEnv, 500 additional updates with the Florence backbone yield gains of 24.91 percentage points over the starting policy and 12.76 points over the strongest continuation baseline.
In a controlled ablation with one training seed in this setting, importance correction improves success by 4.69 percentage points under an identical residual-guided proposal. On the phone packing task with Florence, ReTime reaches 86.7\% task progress at 60 epochs, while Uniform declines from its earlier peak, resulting in a 30.0-point gap (Figure~\ref{fig:budget_horizon}, right).

Our contributions are threefold. \textbf{(i)} We formulate continued VLA adaptation as a temporal allocation problem, decoupling the distribution of training exposure from the underlying optimization objective. \textbf{(ii)} We propose ReTime, a residual-guided temporal resampling method that uses a frozen starting policy to prioritize moments with larger prediction errors, with importance correction preserving the baseline continuation objective and its expected raw gradient. \textbf{(iii)} We demonstrate ReTime's effectiveness across six simulation and real-world settings, and reveal the complementary benefits of temporal allocation and importance correction through controlled experiments, with further evidence from extended training on the phone packing task with Florence.

%% file: sections/related_work.tex
\section{Related Work}
\label{sec:related_work}

\paragraph{Allocation granularity in robot learning.}
Robot-learning pipelines allocate data at several granularities.
Data curation filters unreliable state--action pairs or selects trajectories for behavioral coverage~\citep{zhang2026scizor,wu2026sieve}, while continual-learning methods allocate replay across skills or semantic phases~\citep{chen2026phaser}.
Temporal methods instead emphasize informative moments through keyframes, frame remapping, or variable downsampling~\citep{wen2021keyframe,liu2026adaptoradvancingassistiveteleoperation,yu2026frameskip,guo2025demospeedup}.
Related work also shows that apparent temporal benefits can arise from adding recovery-state coverage rather than reweighting existing observations alone~\citep{liu2026perfectdemo}.
We isolate the latter setting: the corpus, source and trajectory probabilities, observations, and action chunks are fixed, and only the conditional distribution over valid anchors within each trajectory changes.
The resulting question is therefore not which data to collect, retain, or compress, but how often existing temporal supervision should be encountered under a finite continuation budget.

\paragraph{Model-conditioned sampling under a fixed objective.}
Curriculum learning, self-paced learning, active bias, and hard-example mining use difficulty or prediction error to allocate training effort~\citep{bengio2009curriculum,kumar2010selfpaced,chang2017activebias,shrivastava2016ohem}.
Prioritized replay further combines error-based sampling with importance weights~\citep{schaul2016prioritized}, and diffusion models have used importance sampling across noise levels~\citep{nichol2021improved}.
In robot policy learning, VADF adapts sampling over diffusion timesteps and trajectories using online loss signals~\citep{yu2026vadf}.
These methods establish the value of model-conditioned allocation, but they target different sampling units or do not isolate temporal exposure under the baseline continuation objective.

Importance sampling separates encounter frequency from objective weight through probability-ratio correction~\citep{needell2014weighted,katharopoulos2018importance}.
ReTime applies this principle specifically to physical trajectory time within robot demonstrations: a frozen starting policy performs offline residual scoring once, a full-support temporal proposal reallocates temporal exposure, and ordinary $p/q$ importance correction preserves the baseline continuation objective and its expected raw gradient while leaving Flow-Matching time and noise unchanged.
This combination distinguishes our setting along three axes: within-trajectory allocation, model-conditioned residual scores, and objective-preserving continuation training.
Uniform sampling and randomized score assignments then separate the effect of non-uniform exposure from alignment with the residual signal.

%% file: sections/method.tex
\section{Method}
\label{sec:method}

\input{figures/retime_framework}

\subsection{Problem Formulation}
\label{sec:problem_formulation}

With unweighted training losses, sampling a moment more often also increases its contribution to the baseline continuation objective.
Our goal is to change sampling frequency while retaining the baseline objective weights.
Let $d$ denote a data source, $e$ a demonstration trajectory, and $t\in\mathcal{T}_e$ a valid physical-time anchor for an observation--action-chunk pair.
The baseline sampling distribution is $p(d,e,t)=p(d)p(e\mid d)p(t\mid e,d)$, where the baseline temporal distribution is $p(t\mid e,d)=1/N_e$ and $N_e=|\mathcal{T}_e|$.
For per-example loss $\ell_\theta$ and Flow-Matching variables $\xi\sim P_\xi$, the baseline continuation objective is
\begin{equation}
  \continuationLoss_p(\theta) = \mathbb{E}_{(d,e,t)\sim p,\;\xi\sim P_\xi} \bigl[\ell_\theta(d,e,t;\xi)\bigr].
  \label{eq:target_objective}
\end{equation}
We modify only the temporal conditional, replacing $p(t\mid e,d)$ with a full-support temporal proposal $q(t\mid e,d)>0$ on every valid anchor.
The source and trajectory distributions, valid-anchor sets, and $P_\xi$ remain unchanged.

\subsection{ReTime: Residual-Guided Resampling}
\label{sec:retime}

Figure~\ref{fig:retime_framework} summarizes the ReTime pipeline.
Residuals from a frozen starting policy are converted into a temporal proposal that reallocates within-trajectory training exposure, while importance correction compensates for the resulting sampling shift and preserves the baseline continuation objective.

\paragraph{Sparse residual scoring.}
We use a frozen copy of the starting policy to estimate Flow-Matching residuals that identify moments it fits less accurately.
Physical trajectory time $t$ is distinct from Flow-Matching time $\tau$.
Let $c_{e,t}$ denote policy conditioning and $a_{e,t}\in\mathbb{R}^{H\times D}$ a normalized expert action chunk, with horizon $H$ and action dimension $D$.
For Gaussian noise $\epsilon$, the linear path is $x_{\tau,e,t}=(1-\tau)\epsilon+\tau a_{e,t}$ and the target velocity is $u_{e,t}=a_{e,t}-\epsilon$.
Writing $\xi=(\tau,\epsilon)$, the training loss is
\begin{equation}
  \ell_\theta(d,e,t;\xi) = \frac{1}{HD} \bigl\| v_\theta(x_{\tau,e,t},\tau,c_{e,t})-u_{e,t} \bigr\|_F^2.
  \label{eq:fm_loss}
\end{equation}
A frozen copy of the starting policy, $\theta_0$, defines the residual score
\begin{equation}
  s_{e,t} = \mathbb{E}_{\xi\sim P_\xi} \bigl[\ell_{\theta_0}(d,e,t;\xi)\bigr].
  \label{eq:residual}
\end{equation}
To reduce scoring cost, we estimate this score at $\min(K,N_e)$ evenly spaced valid anchors, with $K\geq2$, including both endpoints when $N_e>1$.
Linear interpolation along physical time gives a dense estimate $\widehat{s}_{e,t}$.

\paragraph{Temporal proposal.}
We convert the estimated scores into within-trajectory percentile ranks so that sampling depends on their ordering rather than their numerical gaps. For $N_e>1$,
\begin{equation}
  \rho_{e,t} = \frac{\operatorname{rank}(\widehat{s}_{e,t})-1}{N_e-1}, \qquad r(t\mid e,d) = \frac{\delta+\rho_{e,t}} {\sum_{j\in\mathcal{T}_e}(\delta+\rho_{e,j})}, \quad \delta>0.
  \label{eq:rank_calibration}
\end{equation}
Larger residuals receive larger ranks, with average ranks for ties.
For $N_e=1$, set $\rho_{e,t}=0$ and $r(t\mid e,d)=1$.
Rank calibration therefore defines the residual-guided distribution $r(t\mid e,d)$.
Mixing $r(t\mid e,d)$ with the baseline distribution $p(t\mid e,d)$ gives the temporal proposal
\begin{equation}
  q(t\mid e,d) = (1-\alpha)p(t\mid e,d)+\alpha r(t\mid e,d), \qquad 0\leq\alpha<1.
  \label{eq:mixture}
\end{equation}
This mixture ensures $q(t\mid e,d)\geq(1-\alpha)p(t\mid e,d)$ and therefore retains full support.
Uniform sampling is recovered when $\alpha=0$, all scores are tied, or $N_e=1$.
Offline proposal construction is performed once before continuation training, after which the proposal remains fixed.
We use $K=8$, $\delta=0.1$, and $\alpha=0.2$ unless otherwise stated.

\paragraph{Importance correction.}
Source and trajectory marginals follow the baseline sampling distribution, while anchors are sampled from $q(t\mid e,d)$ and Flow-Matching variables from $P_\xi$.
Because only temporal sampling changes, the importance weight is $w(d,e,t)=p(t\mid e,d)/q(t\mid e,d)$.
For a minibatch of $B$ examples, the importance-corrected continuation loss is
\begin{equation}
  \widehat{\continuationLoss}_{\mathrm{ReTime}}(\theta) = \frac{1}{B}\sum_{i=1}^{B} w(d_i,e_i,t_i)\, \ell_\theta(d_i,e_i,t_i;\xi_i).
  \label{eq:batch_loss}
\end{equation}
Weights are fixed with respect to $\theta$ and applied before batch reduction, without clipping or batch self-normalization.
If an anchor uses multiple Flow-Matching draws, its weight multiplies the loss averaged over those draws.

Conditioned on the fixed proposal, for any fixed $\theta$ with integrable losses and gradients,
\begin{equation}
  \mathbb{E}_{q,\xi}[w\ell_\theta] = \mathbb{E}_{p,\xi}[\ell_\theta] =\continuationLoss_p(\theta), \qquad \mathbb{E}_{q,\xi}[w\nabla_\theta\ell_\theta] = \mathbb{E}_{p,\xi}[\nabla_\theta\ell_\theta].
  \label{eq:objective_preservation}
\end{equation}
These identities follow by cancellation of $q$ with $p/q$ and hold regardless of scoring or interpolation accuracy.
Thus, importance correction preserves the baseline continuation objective and its expected raw gradient.
The mixture also bounds the weights by $0<w\leq(1-\alpha)^{-1}$, giving $w\leq1.25$ at the default $\alpha=0.2$.

The temporal proposal can change stochastic-gradient fluctuations while preserving the expected raw gradient.
Residuals provide a forward-pass signal for this allocation, but do not guarantee variance reduction or improved continuation training; effectiveness is evaluated empirically (Section~\ref{sec:mechanistic_analysis}).
The identities apply to raw gradients at a common parameter value and do not imply identical optimization paths or expected updates after gradient clipping or Adam preconditioning.

\subsection{Efficient Implementation}
\label{sec:efficient_implementation}

Offline proposal construction shards demonstration trajectories across eight GPUs.
Each device evaluates the frozen starting policy in evaluation mode without backpropagation and batches the selected anchors over the prescribed Flow-Matching-time and noise draws.
Expensive policy evaluation is therefore restricted to $K_e=\min(K,N_e)$ anchors per trajectory; linear interpolation, rank calibration, and the baseline mixture are subsequently computed without additional policy evaluations.
The resulting per-trajectory temporal proposals are cached once and reused throughout continuation training, eliminating online rescoring and adding no inference-time computation.

%% file: figures/retime_framework.tex
\begin{figure}[!t]
  \centering
  \includegraphics[width=0.99\linewidth]{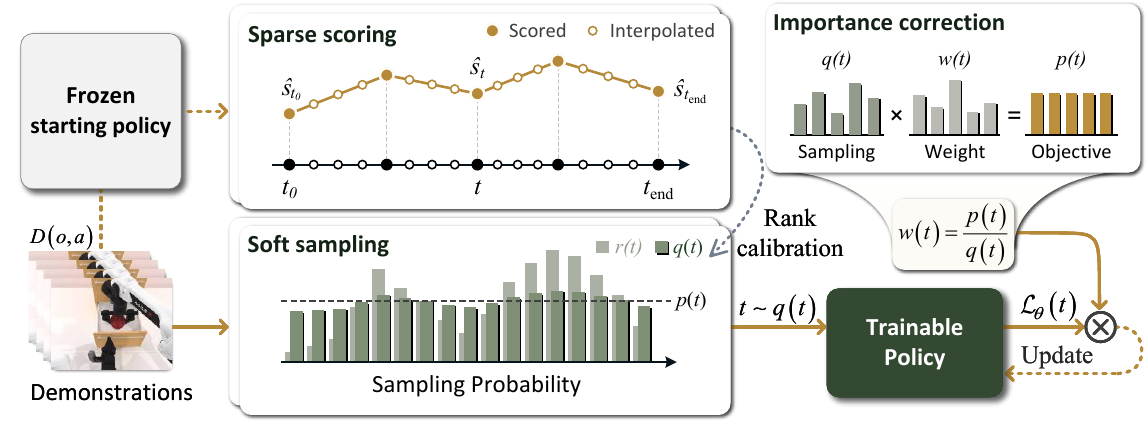}
  \caption{\textbf{ReTime framework.} A frozen copy of the starting policy estimates Flow-Matching residuals at sparse physical-time anchors. Linear interpolation, rank calibration, and a baseline mixture convert these scores into a full-support temporal proposal $q(t)$. The continuation policy samples anchors from $q(t)$ and weights each loss by $w(t)=p(t)/q(t)$, preserving the baseline continuation objective and its expected raw gradient.}
  \label{fig:retime_framework}
\end{figure}

%% file: sections/experiments.tex
\section{Experiments}
\label{sec:experiments}

\subsection{Experimental Setup}
\label{sec:setup}

\textbf{Benchmarks and metrics.} We evaluate GR00T-style policies implemented in StarVLA~\citep{bjorck2025groot,community2026starvla}, with Florence-2~\citep{xiao2024florence} and Qwen3-VL~\citep{bai2025qwen3vl} backbones.
We refer to them as Florence and Qwen, respectively.
Policies continued on Bridge-family demonstrations~\citep{walke2023bridgev2} are evaluated on four WidowX tasks in SimplerEnv~\citep{li2025simpler}, with 96 rollouts per task (384 total).
For RoboTwin~\citep{chen2025robotwin}, we follow~\citet{jing2026mixture} and evaluate 20 tasks under Easy and Hard conditions, with 25 rollouts per task and condition (500 per condition).
Simulation results report binary strict success.

We evaluate on the dual-arm Xtrainer platform using a long-horizon phone packing task (Phone) and a fine-grained bottle picking task (Bottle).
For each task, all methods are evaluated on the same 10 predefined initial object configurations.
Each checkpoint is evaluated three times per configuration, giving 30 rollouts per method and task.
Phone is scored by normalized task progress over three sequential stages---pickup, placement into the box, and lid closing---with one point per completed stage.
Bottle uses binary success and is counted as successful only when the full task is completed.
Additional hardware, task, and evaluation details are provided in Appendix~\ref{app:evaluation_protocols}.

\textbf{Baselines.} Uniform retains the baseline sampling distribution and unweighted loss.
FrameSkip~\citep{yu2026frameskip} scores frames using action and visual-temporal information, retains selected frames, and remaps training samples to them.
KF-Weight~\citep{wen2021keyframe} assigns a $5\times$ loss weight to the 10\% of samples with the largest errors from an action-history predictor, without changing sampling.
Loss-IS~\citep{katharopoulos2018importance} resamples examples according to their current training loss and applies inverse-probability correction.
Appendix~\ref{app:continuation_training} provides implementation details.

\textbf{Continuation protocol.} Within each experimental setting, all methods share the same starting policy state and use the same training data, optimization configuration, and continuation budget.
For Florence and Qwen in simulation, we first train the base policy until the training loss has largely converged.
We then restore the same complete training state and continue for 500 additional updates in the fixed-budget comparisons.
The real-world experiments use matched continuation within each setting.
On Phone, we train the Florence-based policy from epoch 20 to epoch 40.
We also vary the starting checkpoint on SimplerEnv to assess sensitivity to initial policy competence (Section~\ref{sec:sensitivity_analysis}).
Table~\ref{tab:continuation_configurations} gives the simulation checkpoints and optimization settings.

\subsection{Main Results}
\label{sec:main_results}

\input{figures/real_world_rollouts}

\textbf{Simulation.} Table~\ref{tab:main_results} reports continuation-training results across four simulation settings.
Additional training does not necessarily improve an already strong policy.
On RoboTwin, for example, the starting policy with Florence achieves 27.90\% strict success, whereas Uniform, KF-Weight, and Loss-IS decrease to 21.05\%, 20.20\%, and 21.00\%, respectively.
In contrast, ReTime improves upon the Starting Policy in all four simulation settings.
ReTime also achieves the highest average strict success among continuation methods in every setting.
With Florence on SimplerEnv, ReTime averages 61.37\% over three training seeds, outperforming the strongest baseline, Loss-IS at 48.61\%, by 12.76 percentage points.
These results indicate more effective use of the limited continuation budget across backbones and benchmarks.
Sec.~\ref{sec:mechanistic_analysis} uses controlled factorial ablations to compare residual-guided and shuffled sampling with and without importance correction.

\input{tables/main_results}

\textbf{Real-world.} Across 30 Phone rollouts per method, ReTime achieves normalized task-progress scores of 83.33\% with Florence and 91.11\% with Qwen, exceeding the strongest continuation baselines by 16.67 and 17.78 percentage points, respectively.
On Bottle, ReTime achieves 73.33\% success with Florence and 76.67\% with Qwen, compared with 56.67\% and 63.33\% for Loss-IS, respectively.
The evaluation protocol is provided in Appendix~\ref{app:evaluation_protocols}.

Figure~\ref{fig:real_world_rollouts} shows a representative qualitative case.
FrameSkip identifies salient frames from changes in actions and observations, and therefore assigns higher scores around grasping and other phases with pronounced state changes.
In contrast, ReTime residuals peak earlier, during approach and alignment, resulting in nearly opposite temporal emphasis.
Because the phone's initial pose varies, the policy must continuously adjust the end-effector pose before grasping.
Although this interval contains few abrupt action or observation changes, it can still be a major source of policy error.
Consistently, the FrameSkip rollout stalls at the grasp stage, with misalignment already evident beforehand, whereas ReTime allocates more training exposure to this preceding difficult interval. This example suggests that fixed heuristics based on action or observation changes may not align with policy-specific difficulty, whereas frozen-policy residuals provide a task- and policy-dependent temporal signal directly tied to prediction error.

\textbf{Performance under extended continuation.} We extend training with the Florence backbone to test whether ReTime's advantage persists beyond the fixed budget.
On SimplerEnv, extending continuation from 500 to 3{,}000 updates raises strict success from 59.38\% to 64.32\%, with ReTime outperforming Uniform at every 500-update evaluation (Figure~\ref{fig:simulation_continuation}).
Uniform peaks at 47.14\% after 2{,}000 updates, then falls to 42.45\%, close to its 500-update result of 42.19\%.
On Phone, we extend training from the 20-epoch starting checkpoint to 60 epochs, evaluating ten rollouts per checkpoint at 10-epoch intervals.
ReTime reaches 86.7\% task progress, whereas Uniform peaks at 63.3\% at 50 epochs and falls to 56.7\% at 60 epochs (Figure~\ref{fig:budget_horizon}).
These two studies support a sustained benefit from temporal reallocation across the tested budgets, while prolonged uniform continuation can degrade performance.
The simulation sweep uses one continuation-training seed.

\input{figures/continuation_and_efficiency}

\textbf{Adaptation Efficiency.} Figure~\ref{fig:adaptation_efficiency} compares method-specific computational overhead with downstream performance on Phone with the Florence backbone under the same starting policy, training data, continuation budget, and eight-GPU configuration.
The x-axis reports projected additional wall-clock time beyond shared continuation training.
ReTime achieves 83.33\% task progress with only 0.120 hours of one-time offline computation (0.964 GPU-h).
Compared with FrameSkip, ReTime uses 1.56$\times$ as much additional compute (0.964 vs.\ 0.620 GPU-h) but improves task progress by 21.11 percentage points (83.33\% vs.\ 62.22\%).
Repeated online scoring for Loss-IS adds an estimated 207.51 wall-clock hours (1660.09 GPU-h), approximately 1,720$\times$ the additional compute of ReTime.
Loss-IS achieves 66.67\% task progress.
Thus, ReTime retains the low-overhead profile of offline methods while achieving the highest task progress in this comparison.
Appendix~\ref{app:diagnostics_and_compute} describes the timing estimates.

\subsection{Mechanistic Analysis}
\label{sec:mechanistic_analysis}

\textbf{Temporal allocation and residual alignment.} Figure~\ref{fig:temporal_allocation} crosses temporal allocation with and without importance correction (IC).
Uniform samples temporal anchors uniformly.
ReTime constructs residual-induced proposal masses and keeps them aligned with their corresponding temporal locations, assigning higher sampling probability to high-residual moments.
Shuffle uses the same proposal masses as ReTime but randomly permutes their assignment within each trajectory, preserving their multiset while removing residual--temporal alignment.

Averaged across the four simulation settings, the same ordering holds with and without IC: Shuffle improves over Uniform, and ReTime further improves over Shuffle.
With IC, Shuffle exceeds Uniform in all four settings, showing that non-uniform temporal allocation can benefit finite-budget continuation even without residual alignment.
ReTime further exceeds Shuffle by 0.70--4.69 percentage points, indicating an additional benefit from aligning higher sampling probability with residual-indicated moments.
For example, on SimplerEnv with Florence, strict success increases from 42.19\% for Uniform to 54.69\% for Shuffle and 59.38\% for ReTime.

\input{figures/temporal_allocation}

\textbf{Importance correction.} We compare training with and without importance correction under identical temporal proposals.
Across four settings, importance correction improves average strict success from 30.74\% to 32.63\% for Shuffle and from 31.96\% to 34.93\% for ReTime.
For the Florence-based policy on SimplerEnv, adding importance correction increases strict success by 4.69 percentage points under the same residual-guided proposal. The mean gain from correction is larger for residual-guided sampling than for Shuffle.

\textbf{Residual-signal diagnostics.} As shown in Table~\ref{tab:residual_signals}, we first evaluate FM residuals in terms of ranking stability and optimization relevance.
FM residuals exhibit highly consistent rankings across independent estimates (Spearman's $\rho\approx0.96$, with Top-2 overlap above $0.87$) and meaningful correlations with action-gradient magnitude ($\rho=0.650$ for Florence and $0.817$ for Qwen).
Moreover, the FM-residual-guided proposal reduces the second-moment proxy on $79.9\%$ and $95.3\%$ of trajectories, yielding aggregate ratios of $0.975$ and $0.936$ relative to uniform sampling.
These results establish FM residuals as a stable and optimization-relevant signal for temporal allocation.

We further evaluate Action MSE, defined as the squared error between generated and expert action chunks, as an alternative frozen-policy signal. FM residuals yield more stable rankings across both backbones, with higher Spearman's $\rho$ by $0.111$ and $0.051$, and higher Top-2 overlap by $0.163$ and $0.070$ on Florence and Qwen, respectively.
Optimization diagnostics reveal a backbone-dependent trade-off: Action MSE performs better on Florence, whereas FM residuals perform better on Qwen.
On a single training seed for SimplerEnv with Florence, ReTime using Action MSE reaches 57.81\% strict success, retaining 86\% of the gain from the strongest baseline (48.18\%) to ReTime with FM residuals (59.38\%).
We retain FM residuals as the default signal because of their direct alignment with the Flow Matching objective and consistently higher ranking stability.
Appendix~\ref{app:diagnostics_and_compute} provides the diagnostic definitions, including target construction and second-moment estimation.

\input{tables/residual_signals}

\subsection{\texorpdfstring{Sensitivity and Design Choices}{Sensitivity and Design Choices}}
\label{sec:sensitivity_analysis}

We use the Florence-based policy on SimplerEnv to study sensitivity to the residual-mixture strength $\alpha$, scoring resolution $K$, proposal refresh, and starting-policy competence.
Unless otherwise stated, these studies start from the same 20K-update checkpoint and use 500 continuation updates with standard importance correction.
Figure~\ref{fig:sensitivity_analysis} summarizes the $\alpha$, $K$, and initialization analyses.

\input{figures/sensitivity_analysis}

\textbf{Guidance strength.} With $K=8$, performance is stable for $\alpha\in\{0.1,0.2,0.3\}$, achieving 59.64\%, 59.38\%, and 58.85\% strict success, respectively.
Increasing $\alpha$ to $0.4$ reduces performance to 57.29\%, 2.08 percentage points below the default $\alpha=0.2$.
This indicates limited sensitivity within the moderate range and supports $\alpha=0.2$ as a practical default.

\textbf{Scoring resolution and continuation stability.} Across three training seeds, increasing $K$ from 4 to 8 raises mean strict success from 56.34\% to 61.37\% and reduces its standard deviation from 5.74 to 1.95 percentage points.
On a fixed panel of 512 training trajectories, $K=4$ recovers 79.37\% of Full's second-moment proxy reduction, compared with 94.81\% for $K=8$.
With $K=8$, we score 21.1\% of all valid anchors.
Increasing $K$ to 16 raises the fraction of scored anchors to 42.2\% for only 3.8 percentage points of additional proxy recovery, with similar downstream success (60.24\%).
We therefore use $K=8$ to balance scoring cost, performance, and continuation stability; denser scoring improves the offline approximation without further downstream gains in this study.

\textbf{Sensitivity to policy initialization.} We continue checkpoints at 5K, 10K, and 20K updates for 500 additional updates to assess sensitivity to starting-policy competence (Figure~\ref{fig:sensitivity_analysis}d).
At 5K, neither ReTime nor Loss-IS outperforms Uniform.
At 10K, ReTime exceeds Uniform and Loss-IS by 13.02 and 9.38 percentage points, respectively, and retains a 17.19-point advantage over Uniform at 20K.
These results suggest that residual-guided allocation becomes more effective once the starting policy has acquired initial task competence.

\input{tables/proposal_refresh}

\textbf{Proposal refresh.} ReTime keeps its temporal sampling proposal fixed throughout continuation.
To investigate the effect of periodic refreshing, we recompute the proposal from the current policy every 250 or 100 updates during the 500 continuation updates.
Across three seeds, the refreshed proposals remain close to the initial fixed proposal (JSD below $10^{-4}$ bits).
Relative to the fixed setting, refreshing every 250 and 100 updates changes mean strict success by $-0.69$ and $+0.61$ percentage points, respectively, while incurring an additional 25.17 and 102.44 GPU-hours per run (Table~\ref{tab:proposal_refresh}).
These results indicate that, under the continuation budget considered here, periodic refreshing offers no clear downstream benefit commensurate with its computational overhead, supporting the fixed proposal as a more efficient choice.

\subsection{\texorpdfstring{Applicability across Architectures and Learning Objectives}{Applicability across Architectures and Learning Objectives}}
\label{sec:applicability}

We test whether ReTime transfers beyond the GR00T architecture and whether it can accommodate an autoregressive training objective.

\input{tables/policy_objective_transfer}

\textbf{Transfer across architectures.} We evaluate ReTime on LIBERO using the $\pi_{0.5}$ checkpoint released by OpenPI~\citep{black2025pi05,liu2023libero}.
Its reported success rate is 96.85\%.
We retain the default ReTime settings and use the frozen policy's Flow-Matching residuals to score trajectory moments.
Uniform and ReTime each start from this checkpoint and run for 500 updates with the same training seed.
Pooled over three evaluation seeds, ReTime achieves 98.05\% success versus 96.32\% for Uniform, a gain of 1.73 percentage points (Table~\ref{tab:pi05_libero}).
The largest gain is on LIBERO-Long, where success rises from 93.40\% to 97.13\% (+3.73 points).

\textbf{Transfer across learning objectives.} We next extend ReTime to the autoregressive $\pi_0$-FAST policy~\citep{black2024pi0,pertsch2025fast}.
Because importance correction depends only on sampling probabilities, we retain the proposal and correction while replacing the FM residual with the frozen policy's teacher-forced negative log-likelihood, averaged over expert action tokens.
On 20 RoboTwin tasks under matched starting policies and continuation budgets, ReTime achieves 35.90\% average success, compared with 27.03\% for Uniform and 28.45\% for Loss-IS, and performs best under both Clean and Random conditions (Table~\ref{tab:pi0_fast_robotwin}, protocol in Appendix~\ref{app:transfer_protocols}).
Together, these experiments support the applicability of objective-preserving temporal resampling to the tested Flow-Matching and autoregressive policies.

%% file: figures/real_world_rollouts.tex
\begin{wrapfigure}{r}{0.53\linewidth}
  \centering
  \vspace{-1.2em}
  \includegraphics[width=\linewidth]{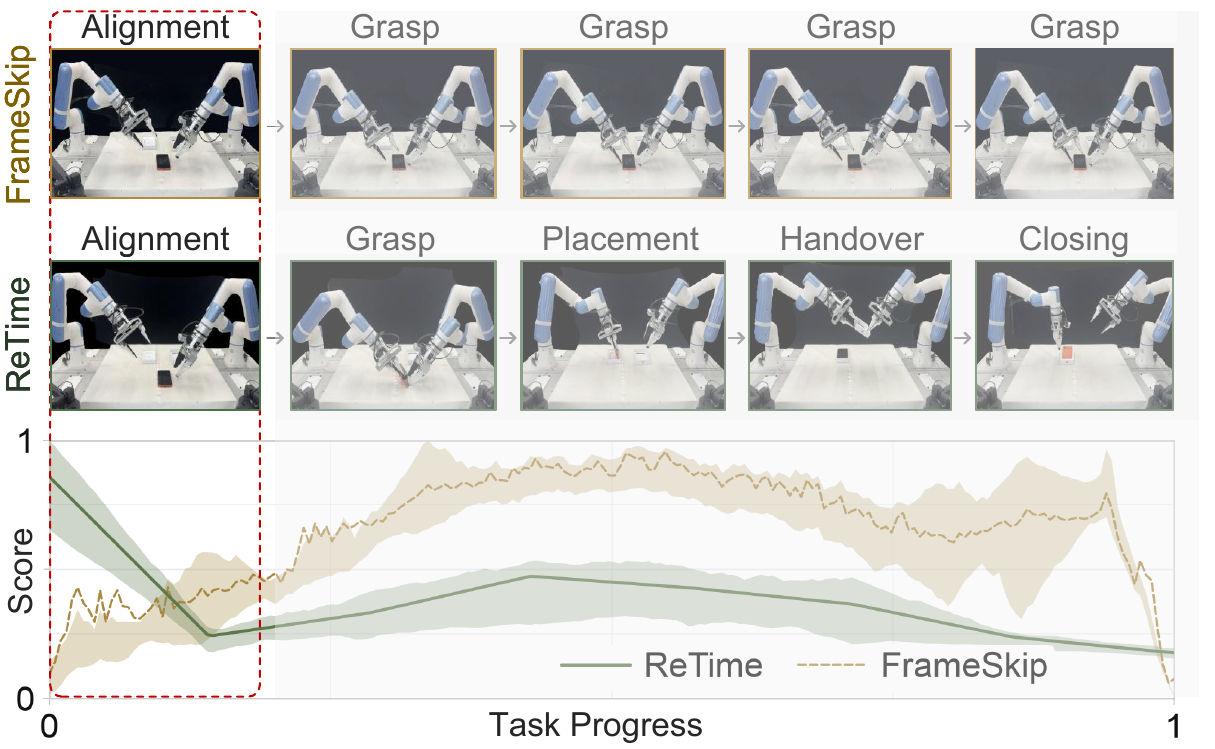}
  \caption{\textbf{Qualitative comparison.} The top two rows show representative FrameSkip and ReTime rollouts, respectively. The bottom panel shows frame-wise scores over normalized task progress. Each curve summarizes 100 demonstration trajectories and is normalized separately.}
  \vspace{-0.6em}
  \label{fig:real_world_rollouts}
\end{wrapfigure}

%% file: tables/main_results.tex
\newcommand{\avgcolor}{gray!8}

\newcommand{\best}[1]{\textbf{#1}}
\newcommand{\secondbest}[1]{\underline{#1}}

\begin{table*}[t]
  \centering
  \caption{\textbf{Policy performance across simulation and real-world continuation settings (\%).} Simulation success is averaged over three continuation-training seeds for SimplerEnv and two for RoboTwin. Bottle reports full-task success; Phone reports normalized three-stage progress. \textbf{Bold} and \underline{underlined} values indicate the best and second-best results, respectively.}
  \label{tab:main_results}

  \setlength{\tabcolsep}{7pt}
  \renewcommand{\arraystretch}{1.08}

  \normalfont\small
  \tablemaxwidth{0.99\textwidth}{%
    \begin{tabular}{@{}clccccccccccc@{}}
      \toprule
      & \multirow{2}{*}{Method} & \multicolumn{5}{c}{SimplerEnv (WidowX)} & \multicolumn{3}{c}{RoboTwin} & \multicolumn{3}{c}{Real-World} \\
      \cmidrule(lr){3-7}
      \cmidrule(lr){8-10}
      \cmidrule(lr){11-13}
      & & \cellcolor{\avgcolor} Avg. & Stack & Carrot & Spoon & Eggplant & \cellcolor{\avgcolor} Avg. & Easy & Hard & \cellcolor{\avgcolor} Avg. & Phone & Bottle \\
      \midrule
      \multirow{6}{*}{\rotatebox[origin=c]{90}{\footnotesize\textsc{Florence}}} & Starting Policy & \cellcolor{\avgcolor} 36.46 & 4.17 & 12.50 & 44.79 & 84.38 & \cellcolor{\avgcolor} 27.90 & 27.40 & \best{28.40} & \cellcolor{\avgcolor} 34.44 & 42.22 & 26.67 \\
      & Uniform & \cellcolor{\avgcolor} 47.92 & 19.44 & 38.19 & 46.88 & \secondbest{87.15} & \cellcolor{\avgcolor} 21.05 & 21.10 & 21.00 & \cellcolor{\avgcolor} 48.33 & 56.67 & 40.00 \\
      & FrameSkip & \cellcolor{\avgcolor} 48.26 & 15.28 & \secondbest{44.10} & 44.44 & \best{89.24} & \cellcolor{\avgcolor} \secondbest{27.95} & \secondbest{29.60} & 26.30 & \cellcolor{\avgcolor} 49.44 & 62.22 & 36.67 \\
      & KF-Weight & \cellcolor{\avgcolor} 43.14 & 13.19 & 41.32 & 39.58 & 78.47 & \cellcolor{\avgcolor} 20.20 & 19.80 & 20.60 & \cellcolor{\avgcolor} 48.33 & 56.67 & 40.00 \\
      & Loss-IS & \cellcolor{\avgcolor} \secondbest{48.61} & \secondbest{26.04} & 30.56 & \secondbest{52.08} & 85.76 & \cellcolor{\avgcolor} 21.00 & 21.90 & 20.10 & \cellcolor{\avgcolor} \secondbest{61.67} & \secondbest{66.67} & \secondbest{56.67} \\
      & ReTime & \cellcolor{\avgcolor} \best{61.37} & \best{32.29} & \best{49.31} & \best{79.86} & 84.03 & \cellcolor{\avgcolor} \best{29.10} & \best{29.90} & \secondbest{28.30} & \cellcolor{\avgcolor} \best{78.33} & \best{83.33} & \best{73.33} \\
      \midrule
      \multirow{6}{*}{\rotatebox[origin=c]{90}{\footnotesize\textsc{Qwen}}} & Starting Policy & \cellcolor{\avgcolor} 33.85 & \secondbest{10.42} & \secondbest{30.21} & 23.96 & 70.83 & \cellcolor{\avgcolor} 6.70 & 7.60 & 5.80 & \cellcolor{\avgcolor} 37.22 & 41.11 & 33.33 \\
      & Uniform & \cellcolor{\avgcolor} 37.33 & 6.25 & 28.47 & 30.90 & 83.68 & \cellcolor{\avgcolor} 8.35 & \secondbest{9.10} & 7.60 & \cellcolor{\avgcolor} 51.67 & 50.00 & 53.33 \\
      & FrameSkip & \cellcolor{\avgcolor} 31.86 & 6.60 & 22.57 & 16.67 & 81.60 & \cellcolor{\avgcolor} 7.80 & 8.30 & 7.30 & \cellcolor{\avgcolor} 58.89 & 71.11 & 46.67 \\
      & KF-Weight & \cellcolor{\avgcolor} 36.63 & 8.68 & 20.14 & \best{32.99} & 84.72 & \cellcolor{\avgcolor} 6.40 & 7.00 & 5.80 & \cellcolor{\avgcolor} 47.78 & 45.56 & 50.00 \\
      & Loss-IS & \cellcolor{\avgcolor} \secondbest{37.67} & 4.51 & 27.08 & \secondbest{32.64} & \secondbest{86.46} & \cellcolor{\avgcolor} \secondbest{8.55} & 9.00 & \secondbest{8.10} & \cellcolor{\avgcolor} \secondbest{68.33} & \secondbest{73.33} & \secondbest{63.33} \\
      & ReTime & \cellcolor{\avgcolor} \best{40.80} & \best{11.46} & \best{32.64} & 31.94 & \best{87.15} & \cellcolor{\avgcolor} \best{10.30} & \best{11.60} & \best{9.00} & \cellcolor{\avgcolor} \best{83.89} & \best{91.11} & \best{76.67} \\
      \bottomrule
    \end{tabular}%
  }

\end{table*}

%% file: figures/continuation_and_efficiency.tex
\begin{wrapfigure}{r}{0.62\textwidth}
  \centering
  \captionsetup{skip=4pt}
  \captionsetup[subfigure]{skip=2pt,hypcap=true}
  \begin{subfigure}[b]{0.48\linewidth}
    \centering
    \includegraphics[width=\linewidth]{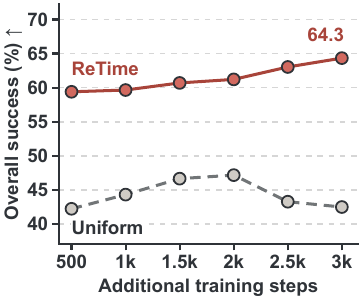}
    \caption{SimplerEnv}
    \label{fig:simulation_continuation}
  \end{subfigure}%
  \hfill
  \begin{subfigure}[b]{0.48\linewidth}
    \centering
    \includegraphics[width=\linewidth]{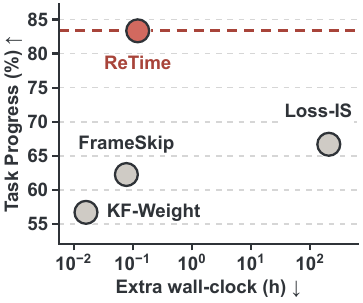}
    \caption{Phone}
    \label{fig:adaptation_efficiency}
  \end{subfigure}
  \caption{\textbf{Continuation budget and adaptation efficiency.} Both panels use the Florence backbone. The red line in (b) marks ReTime's task progress.}
  \label{fig:continuation_and_efficiency}
\end{wrapfigure}

%% file: figures/temporal_allocation.tex
\begin{figure}[t]
  \centering
  \includegraphics[width=0.99\linewidth]{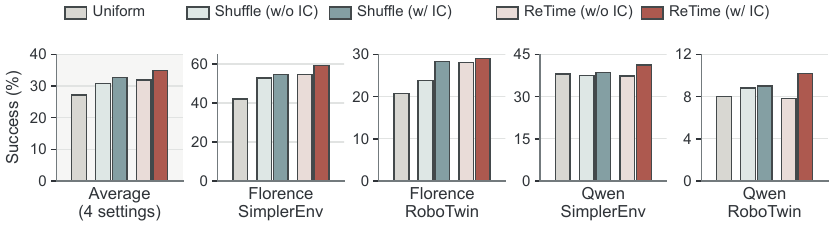}
  \caption{\textbf{Temporal allocation and importance correction.} Average strict success across four simulation settings after 500 additional updates, using one continuation-training seed per setting. Shuffle and ReTime are evaluated with and without importance correction (IC), with Uniform as the reference.}
  \label{fig:temporal_allocation}
\end{figure}

%% file: tables/residual_signals.tex
\begin{table}[t]
  \centering
  \captionsetup{skip=5pt}
  \caption{\textbf{Frozen-policy scoring signals.} Diagnostics of FM residuals and Action MSE on 512 trajectories per backbone. Second-moment statistics are relative to Uniform.}
  \label{tab:residual_signals}
  \small
  \begin{tabular*}{\linewidth}{@{\extracolsep{\fill}}llcccc@{}}
    \toprule
    \multirow{2}{*}{Diagnostic} & \multirow{2}{*}{Metric} & \multicolumn{2}{c}{\sftextbf{Florence}} & \multicolumn{2}{c}{\sftextbf{Qwen}} \\
    \cmidrule(lr){3-4}\cmidrule(l){5-6}
    & & FM residual & Action MSE & FM residual & Action MSE \\
    \midrule
    \multirow{2}{*}{Rank stability} & Spearman $\rho\,\uparrow$ & 0.962 & 0.851 & 0.961 & 0.910 \\
    & Top-2 overlap\,$\uparrow$ & 0.876 & 0.713 & 0.942 & 0.872 \\
    \addlinespace[2pt]
    Gradient alignment & Spearman $\rho\,\uparrow$ & 0.650 & 0.714 & 0.817 & 0.777 \\
    \addlinespace[2pt]
    \multirow{2}{*}{Second moment} & Trajectories improved\,$\uparrow$ & 79.9\% & 83.8\% & 95.3\% & 94.5\% \\
    & Ratio to Uniform\,$\downarrow$ & 0.975 & 0.970 & 0.936 & 0.939 \\
    \bottomrule
  \end{tabular*}
\end{table}

%% file: figures/sensitivity_analysis.tex
\begin{figure}[t]
  \centering
  \includegraphics[width=0.99\linewidth]{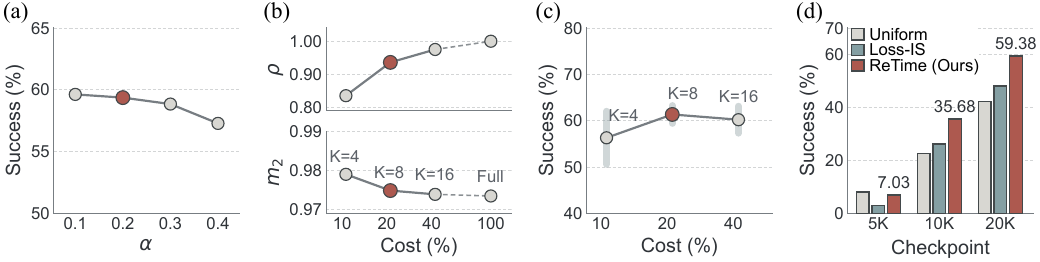}
  \caption{\textbf{Sensitivity analysis on SimplerEnv with Florence.} (a) Guidance strength $\alpha$. (b) Proposal fidelity versus scoring cost: rank correlation with Full scoring (top) and second-moment ratio $m_2$ (bottom); Full scores all valid anchors. (c) Scoring resolution $K$; error bars show $\pm1$ s.d.\ over three seeds. (d) Starting checkpoint. Panels (a) and (d) use one continuation-training seed. Red markers in (a)--(c) indicate the default setting.}
  \label{fig:sensitivity_analysis}
  \vspace{-0.6em}
\end{figure}

%% file: tables/proposal_refresh.tex
\sbox{\tablewidthbox}{%
  \footnotesize
  \setlength{\tabcolsep}{9pt}%
  \begin{tabular}{@{}lccc@{}}
    \toprule
    Proposal & Succ.\,(\%)$\uparrow$ & JSD & +GPU-h$\downarrow$ \\
    \midrule
    Fixed (ours) & 61.37 & -- & -- \\
    Every 250 & 60.68 & $6.1{\times}10^{-5}$ & 25.17 \\
    Every 100 & 61.98 & $9.1{\times}10^{-5}$ & 102.44 \\
    \bottomrule
  \end{tabular}%
}
\begin{wraptable}{r}{\wd\tablewidthbox}
  \centering
  \captionsetup{justification=raggedright}
  \caption{\textbf{Effect of proposal \mbox{refresh frequency.}}}
  \label{tab:proposal_refresh}
  \usebox{\tablewidthbox}
\end{wraptable}

%% file: tables/policy_objective_transfer.tex
\begin{table}[t]
  \centering
  \caption{\textbf{Transfer across architectures and learning objectives (success, \%).} In (a), we pool results over three evaluation seeds after one 500-update run per method. $^\dagger$Starting scores as reported by OpenPI, not re-evaluated. \textbf{Bold} and \underline{underlined} values indicate the best and second-best results per column.}
  \label{tab:policy_objective_transfer}
  \footnotesize
  \setlength{\tabcolsep}{4pt}
  \renewcommand{\arraystretch}{1.08}
  \begin{subtable}[t]{0.54\linewidth}
    \centering
    \caption{$\pi_{0.5}$ on LIBERO}
    \label{tab:pi05_libero}
    \input{tables/pi05_libero}
  \end{subtable}\hfill
  \begin{subtable}[t]{0.43\linewidth}
    \centering
    \caption{$\pi_0$-FAST on RoboTwin}
    \label{tab:pi0_fast_robotwin}
    \input{tables/pi0_fast_robotwin}
  \end{subtable}
\end{table}

%% file: tables/pi05_libero.tex
\footnotesize
\setlength{\tabcolsep}{2pt}
\par\noindent
\begin{tabular*}{\linewidth}{@{\extracolsep{\fill}}>{\vphantom{$\pi_{0.5}^\dagger$}}lccccc@{}}
  \toprule
  Method & \cellcolor{\avgcolor}Overall & Spatial & Object & Goal & Long \\
  \midrule
  $\pi_{0.5}^\dagger$ & \cellcolor{\avgcolor}\underline{96.85} & \textbf{98.80} & 98.20 & \textbf{98.00} & 92.40 \\
  Uniform & \cellcolor{\avgcolor}96.32 & 96.20 & \underline{99.00} & 96.67 & \underline{93.40} \\
  ReTime & \cellcolor{\avgcolor}\textbf{98.05} & \underline{98.20} & \textbf{99.07} & \underline{97.80} & \textbf{97.13} \\
  \bottomrule
\end{tabular*}%

%% file: tables/pi0_fast_robotwin.tex
\footnotesize
\par\noindent
\begin{tabular*}{\linewidth}{@{\extracolsep{\fill}}>{\vphantom{$\pi_{0.5}^\dagger$}}lccc@{}}
  \toprule
  Method & \cellcolor{\avgcolor}Avg. & Clean & Random \\
  \midrule
  Uniform & \cellcolor{\avgcolor}27.03 & 26.55 & \underline{27.50} \\
  \vphantom{$\pi_{0.5}$}Loss-IS & \cellcolor{\avgcolor}\underline{28.45} & \underline{29.45} & 27.45 \\
  ReTime & \cellcolor{\avgcolor}\textbf{35.90} & \textbf{37.60} & \textbf{34.20} \\
  \bottomrule
\end{tabular*}%

%% file: sections/conclusion.tex
\section{Conclusion}
\label{sec:conclusion}

We presented ReTime, which decouples temporal allocation from objective reweighting through residual-guided resampling and importance correction.
ReTime achieves the highest average performance across six simulation and real-world settings with Florence and Qwen.
This advantage over Uniform persists during extended training on the phone packing task with Florence.
Controlled experiments reveal three complementary benefits: with importance correction, Shuffle outperforms Uniform, demonstrating the value of non-uniform temporal exposure; ReTime further outperforms Shuffle, highlighting the importance of residual--time alignment; and importance correction improves mean strict success for both non-uniform proposals.
These findings highlight temporal allocation as a distinct design dimension in VLA continuation, enabling targeted training effort without altering the underlying learning objective.

ReTime improves the use of existing demonstrations but cannot compensate for missing task-relevant behaviors in the training data.
Both extended studies (phone packing and SimplerEnv) use Florence, with one continuation-training seed in simulation.
Moreover, frozen-policy residuals measure prediction errors rather than the expected benefit of further training, which may limit their effectiveness when the starting policy lacks basic task competence.
Future work will scale ReTime to large-scale pre-training on heterogeneous multi-embodiment data, where temporal allocation can shape how training compute is distributed across demonstrations, and will investigate adaptive proposal refresh to account for evolving policy learning.

%% file: appendices/appendix.tex
\clearpage
\setcounter{figure}{0}
\setcounter{table}{0}
\setcounter{equation}{0}
\renewcommand{\thefigure}{S\arabic{figure}}
\renewcommand{\thetable}{S\arabic{table}}
\renewcommand{\theequation}{S\arabic{equation}}
\renewcommand{\theHfigure}{supp.\arabic{figure}}
\renewcommand{\theHtable}{supp.\arabic{table}}
\renewcommand{\theHequation}{supp.\arabic{equation}}
\suppressfloats[t]
{\huge\sffamily\color{accentcolor}Appendix\par}
\appendix
\input{appendices/experimental_protocols}

%% file: appendices/experimental_protocols.tex
\section{Experimental and Evaluation Protocols}
\label{app:experimental_protocols}

\subsection{Continuation Training}
\label{app:continuation_training}

Table~\ref{tab:continuation_configurations} gives the starting checkpoints and optimization settings for the four simulation comparisons.
For each training seed, all methods restore the same model, optimizer, learning-rate schedule, and update counter.
We then initialize the data order and Flow-Matching noise from that seed and update all parameters, including the vision--language backbone and the DiT-B action head.
ReTime outperformed the strongest continuation baseline in overall success in all 10 seed-matched comparisons underlying Table~\ref{tab:main_results}.
The Bridge policies use one camera view and predict $16\times7$ action chunks.
The RoboTwin policies use three views and predict $50\times14$ chunks.

\input{tables/continuation_configurations}

\paragraph{Sampling and baselines.}
At each scored anchor, ReTime averages four independent residual estimates.
Each evaluates the policy at four midpoint quantiles of its Flow-Matching time distribution, with opposite Gaussian noise draws at each quantile.
Anchors in a scoring batch share these draws.
FrameSkip retains 20\% of frames (at least five per trajectory) and uses one full-frame microbatch after every five remapped microbatches.
KF-Weight fits a nine-action history predictor and an error threshold separately for each data source.
At each update, Loss-IS scores $3b$ candidates with the current policy, then draws $b$ examples with replacement in proportion to their losses.
Loss-IS thus uses the same backward-batch size as the other methods.

\subsection{Simulation and Real-World Evaluation}
\label{app:evaluation_protocols}

\paragraph{Task panels.}
SimplerEnv uses a 5-Hz control rate and a limit of 120 policy steps per rollout.
The fixed RoboTwin panel comprises Adjust bottle, Click bell, Open laptop, Turn switch, Beat block with hammer, Rank blocks (RGB), Handover block, Handover microphone, Pick dual bottles, Dump bin into big bin, Grab roller, Hang mug, Lift pot, Shake bottle, Place A to B (left), Place bread in basket, Place cans in plastic box, Put object in cabinet, Rotate QR code, and Stack three blocks.
For Florence and Qwen, overall RoboTwin success pools the 500 Easy and 500 Hard trials per checkpoint.

\paragraph{Real-world evaluation.}
Figure~\ref{fig:real_world_setup} shows the dual-arm Xtrainer platform~\citep{yu2026maskwam}.
The policy observes a head-mounted RGB camera, two wrist cameras, and robot state, and predicts 16-step chunks of absolute end-effector poses and gripper commands at 10\,Hz.
The training sets contain 305 Phone and 400 Bottle demonstrations.
For the Florence-based policy on Phone, ReTime restores the full training state at epoch 20 (17{,}460 updates), while Uniform continues from that point uninterrupted.

\input{figures/real_world_setup}

For each trial, we reset the objects and fixtures to their designated configuration and run the policy for 60\,s without human intervention.
Two evaluators independently score the recorded trial. A stage counts only when both agree it was completed.
The main comparison repeats each of ten configurations three times per method, backbone, and task.
For extended training on Phone with Florence, we use ten rollouts per checkpoint.
Section~\ref{sec:setup} defines Phone stage progress and Bottle full-task success.

Across the 40 configuration-level comparisons in Table~\ref{tab:real_world_configuration_comparison}, ReTime scores higher than Loss-IS in 20, ties in 16, and scores lower in four.
For both tasks and both backbones, ReTime retains its lead after any one configuration is excluded.
The smallest margin is 7.41 percentage points on Bottle with Qwen.

\input{tables/real_world_configuration_comparison}

\subsection{Diagnostic Measures and Compute Costs}
\label{app:diagnostics_and_compute}

\paragraph{Residual rankings and gradient second moments (Table~\ref{tab:residual_signals}).}
We score eight anchors on each of 512 trajectories per backbone.
To measure reliability, we split four estimates into two pairs, average each pair, and compare the two within-trajectory rankings.
We pool these ranks across trajectories for Spearman's $\rho$.
Top-2 overlap is the mean fraction of the two highest-ranked anchors shared by both estimates.
To measure gradient alignment, we compare score ranks with ranks of $h_i$, the root-mean-square norm of the per-draw action-model gradient at anchor $i$, using independent draws with the backbone features detached.
For each trajectory, the second-moment proxy is $M(q)=\sum_i p_i^2 h_i^2/q_i$, where $p_i$ is uniform over the evaluated anchors and $q_i$ is their proposal probability.
Table~\ref{tab:residual_signals} reports the fraction of trajectories with $M(q)<M(p)$ and the ratio of the two trajectory means.
The sparse-to-Full comparison in Figure~\ref{fig:sensitivity_analysis}b uses all 19{,}375 valid anchors on the Florence panel.
In Figure~\ref{fig:temporal_allocation}, importance correction restores the baseline objective in expectation and can also change gradient variability, so the ablation cannot isolate the contribution of objective preservation to the observed gain.

\paragraph{Timing (Figure~\ref{fig:adaptation_efficiency}).}
We estimate the extra cost beyond the 17{,}460 shared updates on eight GPUs for Phone with Florence.
For online timing, we measure each update with CUDA synchronization and use the slowest of the eight devices.
We discard three warm-up updates and take the median of the next seven.
We project the per-update time difference between Loss-IS and Uniform over the continuation budget.
For offline scoring, we time 16 Phone demonstrations, discard the first, and extrapolate the mean over the remaining 15 to all 305.
For KF-Weight, we project one predictor-training epoch to 300 and add one prediction pass.
Offline wall-clock estimates assume eight-way parallel execution.

\subsection{Transfer Protocols}
\label{app:transfer_protocols}

On LIBERO~\citep{liu2023libero}, Uniform and ReTime each continue once from the released $\pi_{0.5}$ checkpoint using the OpenPI \texttt{pi05\_libero} configuration.
Both resume the learning-rate schedule at update 30{,}000 and train all parameters for 500 updates with batch size 256 and the same training seed.
For each of three evaluation seeds, each checkpoint receives 50 trials per task on ten tasks in each of four suites (6{,}000 trials per checkpoint).
On RoboTwin, the $\pi_0$-FAST methods share a 30{,}000-update starting policy.
Each checkpoint receives 100 trials per task and condition on the same 20 tasks, under Clean and Random conditions.

%% file: tables/continuation_configurations.tex
\begin{table}[htbp]
  \centering
  \caption{\textbf{Simulation continuation settings.} Each policy resumes from the indicated update and trains for 500 more. Learning rates are listed for the remaining parameters, vision--language backbone, and action head, respectively.}
  \label{tab:continuation_configurations}
  \appendixTableStyle
  \begin{tabular*}{\linewidth}{@{\extracolsep{\fill}}llrrlc@{}}
    \toprule
    Backbone & Benchmark & Start update & Global batch & Optimizer & Learning rates \\
    \midrule
    Florence & SimplerEnv & 20{,}000 & 64 & AdamW & $3{\times}10^{-5}/10^{-5}/10^{-4}$ \\
    Qwen & SimplerEnv     & 29{,}000 & 48 & 8-bit AdamW & $3{\times}10^{-5}/10^{-5}/10^{-4}$ \\
    Florence & RoboTwin   & 10{,}000 & 64 & AdamW & $10^{-5}/10^{-5}/10^{-4}$ \\
    Qwen & RoboTwin       & 11{,}000 & 40 & 8-bit AdamW & $10^{-5}/10^{-5}/10^{-4}$ \\
    \bottomrule
  \end{tabular*}
\end{table}

%% file: figures/real_world_setup.tex
\begin{figure}[t]
  \centering
  \includegraphics[width=0.98\linewidth]{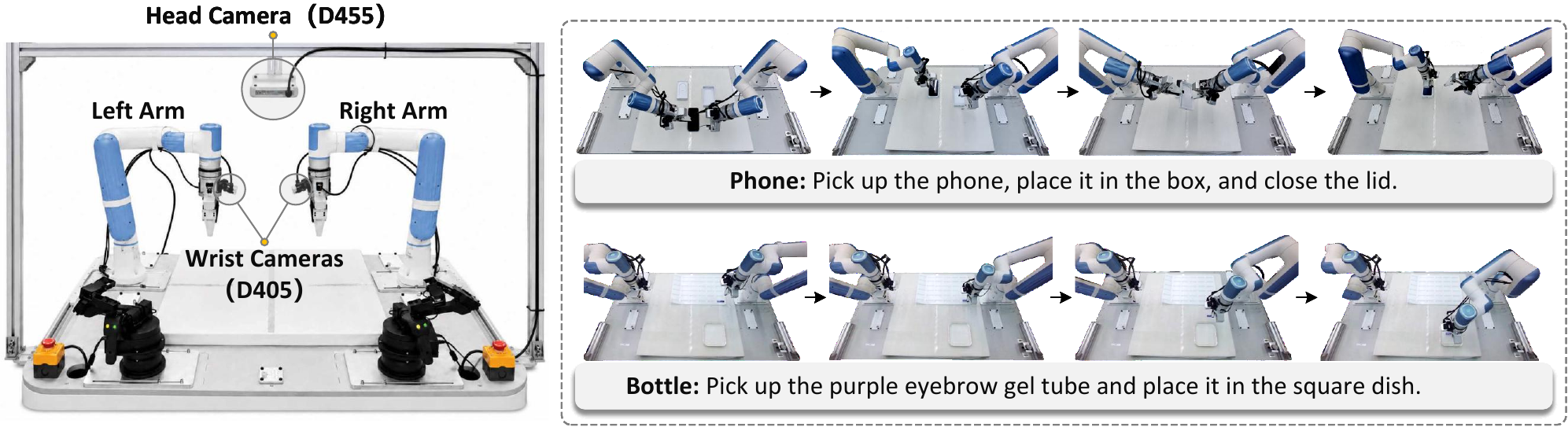}
  \caption{\textbf{Real-world evaluation setup and task execution.} The shared dual-arm Xtrainer platform is shown on the left. Representative Phone and Bottle execution stages are shown in the upper and lower rows, respectively.}
  \label{fig:real_world_setup}
\end{figure}

%% file: tables/real_world_configuration_comparison.tex
\begin{table}[H]
  \centering
  \caption{\textbf{Configuration-level comparison with Loss-IS.} Wins, ties, and losses compare ReTime with Loss-IS using Phone stage points or Bottle successes summed over three rollouts per configuration. Margins are ReTime minus Loss-IS in percentage points (pp). The full margin uses all ten configurations per setting. The leave-one-out (LOO) range gives the smallest and largest margins obtained by omitting one configuration at a time.}
  \label{tab:real_world_configuration_comparison}
  \appendixTableStyle
  \begin{tabular*}{\linewidth}{@{\extracolsep{\fill}}llccccc@{}}
    \toprule
    \multirow{2}{*}{\textbf{Backbone}} & \multirow{2}{*}{\textbf{Task}} & \multicolumn{3}{c}{\textbf{Configurations}} & \multicolumn{2}{c}{\textbf{Margin (pp)}} \\
    \cmidrule(lr){3-5}\cmidrule(l){6-7}
    & & Win & Tie & Loss & Full & LOO range \\
    \midrule
    \multirow{2}{*}{Florence} & Phone & 5 & 4 & 1 & $+16.67$ & $[+12.35,\,+19.75]$ \\
    & Bottle & 5 & 5 & 0 & $+16.67$ & $[+14.81,\,+18.52]$ \\
    \addlinespace
    \multirow{2}{*}{Qwen} & Phone & 6 & 2 & 2 & $+17.78$ & $[+13.58,\,+22.22]$ \\
    & Bottle & 4 & 5 & 1 & $+13.33$ & $[+7.41,\,+18.52]$ \\
    \midrule
    \multicolumn{2}{@{}l}{\textbf{Total}} & \textbf{20} & \textbf{16} & \textbf{4} & \textemdash & \textemdash \\
    \bottomrule
  \end{tabular*}
\end{table}